%% file: main.tex
\documentclass[11pt]{article}

\usepackage[preprint]{acl}

\usepackage{times}
\usepackage{latexsym}
\usepackage[T1]{fontenc}
\usepackage[utf8]{inputenc}
\usepackage{microtype}
\usepackage{inconsolata}
\usepackage{graphicx}
\usepackage{makecell}
\usepackage{amssymb}
\usepackage{booktabs}
\usepackage{multirow}
\usepackage{amsmath}
\usepackage{booktabs}
\usepackage{graphicx}
\usepackage[table]{xcolor}
\usepackage{enumitem}
\usepackage{array}
\usepackage{pifont}
\usepackage{arydshln}
\usepackage{tabularx}
\usepackage[table]{xcolor}
\usepackage{tcolorbox}
\graphicspath{{figures/}}

\title{SHEMA: Learning to Listen with Temporal-Depth Prefixes for Frozen SpeechLLMs}

\author{
    Yunsu Kim \\
    Department of \\
    Artificial Intelligence \\
    Sungkyunkwan University \\
    \texttt{diakys@g.skku.edu}
    \And
    Eunil Park\thanks{Corresponding author.} \\
    Department of \\
    Applied Artificial Intelligence \\
    Sungkyunkwan University \\
    \texttt{eunilpark@skku.edu}
}
\begin{document}

\maketitle

\begin{abstract}

Existing SpeechLLM adaptation methods primarily focus on improving language model reasoning, while largely overlooking how incoming speech is represented during streaming. We propose SHEMA, a listening-centric framework that steers intermediate speech representations through temporal-depth-conditioned prefixes. A lightweight prefix generator is trained solely with downstream response supervision, keeping both the speech encoder and LLM decoder frozen. Across two SpeechLLM backbones and three tasks, SHEMA consistently outperforms parameter-matched encoder LoRA, while achieving competitive performance with LLM-side LoRA in several settings. 
Representation analyses reveal multidimensional perturbations that remain distinguishable through the frozen LLM decoder. Inference-time interventions further confirm their functional importance, highlighting the effectiveness of steering how SpeechLLMs listen rather than modifying how they reason.

\end{abstract}

\input{sections/01_introduction}

\input{sections/02_related_work}

\input{sections/03_method}

\input{sections/04_experiments}

\input{sections/05_analysis}

\input{sections/06_conclusion}

\input{sections/07_limitations}

\bibliography{reference}
\input{sections/08_Appendix}

\end{document}

%% file: sections/01_introduction.tex
\section{Introduction}
Recent Speech Large Language Models (SpeechLLMs)
have evolved beyond speech transcription toward
directly performing question answering, dialogue,
and reasoning from speech input
\citep{zhang2023speechgpt,chu2024qwen2audio,tang2024salmonn}.
A typical SpeechLLM processes incoming speech
through a speech encoder and passes the resulting
representations to a language model for reasoning
and response generation.
Recent omni-modal models further adopt streaming
speech encoders
\citep{ma2024lslm,xu2025qwen25omni,wang2025freezeomni},
enabling speech to be processed incrementally as
it arrives.

\begin{figure}[h]
    \centering
    \includegraphics[width=\columnwidth]{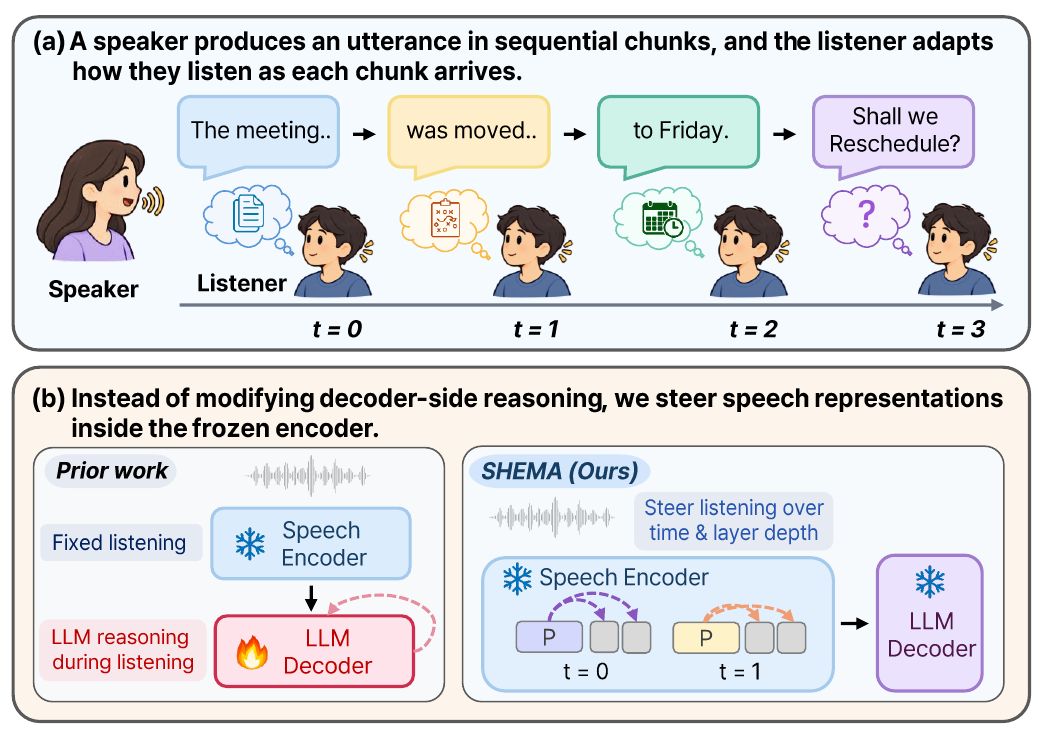}
\caption{
Motivation for \textbf{\textit{SHEMA}}.
(a) Human listening dynamically varies as speech
unfolds, rather than following a fixed processing
pattern.
(b) Unlike decoder-centered adaptation,
\textbf{\textit{SHEMA}} steers intermediate speech
representations across time and encoder depth
while keeping the pretrained SpeechLLM frozen.
}
    \label{fig:motivation}
\end{figure}

Task-specific adaptation of SpeechLLMs often focuses on
fine-tuning language-model-side components to improve
reasoning and response generation
\citep{das2024speechverse,shan2025enhancing}.
However, response quality depends not only on how
the language model reasons, but also on how speech
is represented before reaching it.
As illustrated in Figure~\ref{fig:motivation}(a),
human listening is a dynamic process in which
the way incoming speech is perceived can vary
as an utterance unfolds.
This perspective raises a fundamental question:

\begin{tcolorbox}[
colback=gray!3,
colframe=black!35,
boxrule=0.4pt,
arc=4pt,
left=8pt, right=6pt, top=4pt, bottom=4pt
]
\emph{Can we improve a SpeechLLM's responses by adapting how it listens over time?}
\end{tcolorbox}

A common approach to speech encoder adaptation is to update encoder parameters using methods such as LoRA \citep{hu2022lora}.
Prior studies have also explored prompt tuning by introducing learnable prompts into intermediate encoder layers \citep{liu2022ptuningv2,jia2022vpt,yang25p_interspeech}.
However, these approaches typically apply adaptations shared across temporal positions, without explicitly varying them as speech unfolds.
Moreover, existing speech prompt tuning methods primarily target specific speech tasks, such as ASR, or introduce speech-derived prompts at the LLM input.
In contrast, we explore whether a frozen speech
encoder can process different parts of an utterance
with distinct representation biases without
modifying its pretrained weights.

To this end, we propose \textbf{\textit{SHEMA}},
a listening-centric adaptation framework that
steers intermediate speech representations
according to temporal position and encoder depth.
As illustrated in Figure~\ref{fig:motivation}(b),
SHEMA generates lightweight temporal--depth prefixes
that temporarily participate in encoder self-attention,
allowing the same frozen encoder to process different
speech segments with different representation biases.
Trained solely through downstream response supervision,
SHEMA adapts the listening process without modifying
the pretrained SpeechLLM weights.

Across two SpeechLLM backbones and three speech
reasoning/QA tasks, \textbf{\textit{SHEMA}}
outperforms parameter-matched LoRA
\citep{hu2022lora} and deep prompt tuning \citep{liu2022ptuningv2}
in all six settings, while outperforming
higher-rank LoRA in five settings.
Our analyses reveal window-dependent perturbation
directions and broader effective perturbation
geometry before the LLM.
Furthermore, inference-time rank truncation
shows that preserving multiple perturbation
directions is important for prediction in
most settings.

Our contributions are summarized as follows:
\begin{itemize}[leftmargin=12pt]
    \item \textbf{Listening-centric adaptation for frozen SpeechLLMs.}
    We propose \textbf{\textit{SHEMA}}, which steers intermediate speech representations across time and encoder depth using lightweight prefixes while keeping the pretrained SpeechLLM backbone frozen.
    \item \textbf{Parameter-efficient adaptation.}
    Across two SpeechLLM backbones and three downstream tasks, \textbf{\textit{SHEMA}} outperforms parameter-matched LoRA and deep prompt tuning in all six settings.
    
\item \textbf{Functional characterization of temporal steering.}
We characterize SHEMA's representation changes
from intermediate encoder layers to the frozen
LLM decoder and demonstrate the functional
importance of multidimensional perturbations
through inference-time interventions.

\end{itemize}

%% file: sections/02_related_work.tex
\section{Related Work}

\subsection{Thinking While Listening in Streaming Speech Models}

Recent SpeechLLMs enable continuous speech processing
and full-duplex interaction
\citep{ma2024lslm,defossez2024moshi,
wang2025freezeomni,xu2025qwen25omni,shanks2026},
while other studies investigate concurrent reasoning
during speech reception
\citep{shih2025thinkwhilelistening,wu2026flair}.
Unlike these approaches, \textbf{\textit{SHEMA}}
adapts intermediate speech representations within
a frozen encoder without modifying LLM reasoning
or decoding procedures.

\subsection{Prompt-based Adaptation of Speech Models}

 Prefix-Tuning and P-Tuning v2 introduce
continuous prompts across Transformer layers
\citep{li2021prefixtuning,liu2022ptuningv2},
while deep visual prompt tuning extends layer-wise
prompt injection to vision encoders
\citep{jia2022vpt}.
These methods typically learn prompts that remain
fixed for a given layer across input positions,
rather than explicitly conditioning them on
temporal progression.

Prompt-based adaptation has also been explored
for speech encoders, including non-native speech
recognition, code-switching ASR, and speaker
verification
\citep{yoon2023intapt,yang25p_interspeech,
li24e_interspeech}.
These approaches primarily optimize prompts for
task-specific speech encoders, without explicitly
conditioning layer-wise interventions on
streaming temporal positions.

Another line of work transforms speech into
continuous prompts for language models
\citep{liang2025acoustic,baskar24_interspeech,
deng2025wav2prompt}.
These approaches primarily adapt the speech-to-LLM
interface by supplying speech-derived representations
as language model inputs, rather than directly
steering intermediate speech encoder layers.
In contrast, \textbf{\textit{SHEMA}} generates
temporal--depth-conditioned prefixes within the
frozen streaming speech encoder and optimizes
them solely through downstream LLM response
supervision.

%% file: sections/03_method.tex
\begin{figure*}[h]
    \centering
    \includegraphics[width=\textwidth]{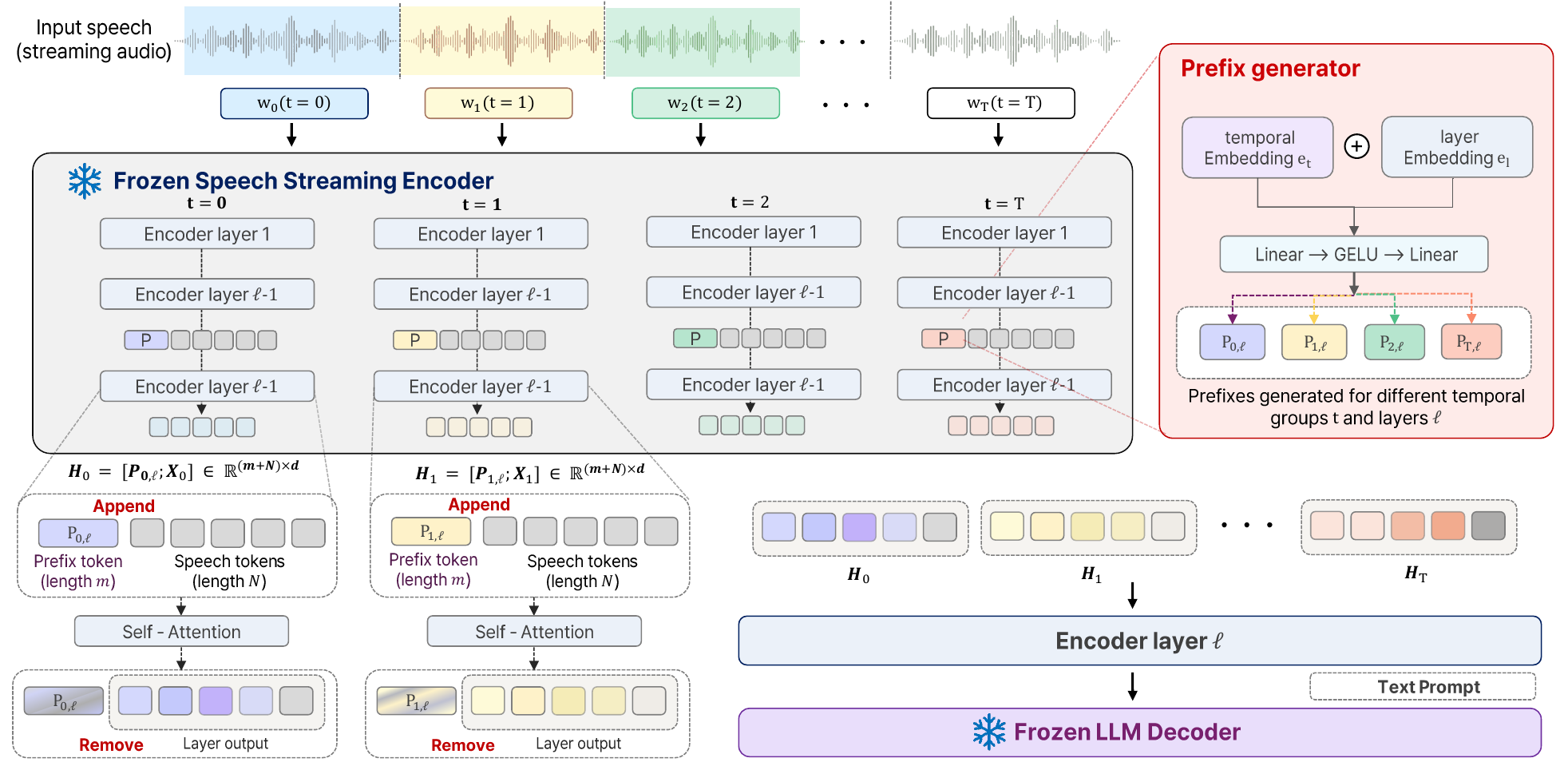}
    \caption{
    Overview of \textbf{\textit{SHEMA}}.
    Streaming speech is processed as temporally ordered groups by a frozen speech encoder, while a prefix generator produces lightweight prefixes conditioned on temporal position \(t\) and encoder layer \(\ell\).
    At the target layer, each prefix is temporarily prepended to the current speech tokens, participates in self-attention within the same temporal group, and is then removed so that only the updated speech-token representations continue through the encoder.
    The resulting speech representations are finally passed to a frozen LLM decoder for response generation.
    }
    \label{fig:shema_overview}
\end{figure*}

\section{Method}
\subsection{Problem Formulation}

A streaming SpeechLLM processes an input speech sequence \(x\) as a sequence of temporally ordered native speech windows \citep{xu2025qwen25omni,wang2025freezeomni},
\begin{equation}
x = \{x_1, x_2, \ldots, x_T\}.
\label{eq:speech_windows}
\end{equation}

We denote a pretrained SpeechLLM by an audio encoder \(E\), a modality projector \(P\), and a language decoder \(D\). The encoder processes incoming speech windows sequentially and produces speech representations projected into the language model input space for downstream response generation.

Let the pretrained backbone parameters be:
\begin{equation}
\theta = \{\theta_E, \theta_P, \theta_D\},
\label{eq:backbone_params}
\end{equation}
and let \(\phi\) denote the trainable parameters of the proposed prefix generator. During training, we keep \(\theta\) fixed and optimize only \(\phi\) using downstream response supervision.

\subsection{Temporal--Depth Prefix Intervention}

\subsubsection{Prefix Generation}

Let the hidden speech representation and the corresponding prefix at temporal group \(t\) and encoder layer \(l\):
\begin{equation}
\begin{aligned}
H_{t,l} &\in \mathbb{R}^{N_t \times d_a},\\
P_{t,l} &\in \mathbb{R}^{K \times d_a},
\end{aligned}
\label{eq:representation_shapes}
\end{equation}
where \(N_t\) is the number of speech tokens, \(d_a\) is the hidden dimension of the speech encoder, and \(K\) is the number of prefix vectors generated for each temporal--depth coordinate \((t,l)\).

Prefix generation is conditioned solely on the temporal group index \(t\) and encoder layer index \(l\). We assign a learnable temporal embedding \(e_t^{\mathrm{time}}\) to each temporal group and a learnable layer embedding \(e_l^{\mathrm{layer}}\) to each target encoder layer. The two embeddings are combined as
\begin{equation}
e_{t,l}
=
e_t^{\mathrm{time}}
+
e_l^{\mathrm{layer}}.
\label{eq:temporal_depth_embedding}
\end{equation}

We define a lightweight prefix generator
\(G_{\phi}\), parameterized by \(\phi\), that maps
the combined temporal--depth embedding \(e_{t,l}\)
to \(K\) prefix vectors:
\begin{equation}
P_{t,l}
=
G_{\phi}(e_{t,l})
\in \mathbb{R}^{K \times d_a}.
\label{eq:prefix_generation}
\end{equation}

The generator does not receive the speech content or intermediate hidden representations as input. The same generator is shared across all temporal groups and target encoder layers. Therefore, \textbf{\textit{SHEMA}} does not independently learn a prefix for every time--layer pair, but instead learns a shared mapping from temporal and depth coordinates to prefix activations. This allows the intervention to vary across both the temporal progression of streaming speech and the representation hierarchy, while keeping the number of trainable parameters small.

\subsubsection{Window-Grouped Layer-Local Intervention}

Streaming speech encoders operate at different native temporal resolutions, with each backbone processing speech using its own native audio-window duration. We group \(g\) consecutive native windows and assign them a shared temporal index:
\begin{equation}
t(i)
=
\left\lfloor
\frac{i}{g}
\right\rfloor,
\label{eq:window_grouping}
\end{equation}
where \(i\) denotes the native window index. All native windows within the same group share the same temporal embedding \(e_{t(i)}^{\mathrm{time}}\), and therefore the same temporal condition for a given encoder layer. A smaller group size allows the prefix to vary more frequently throughout the utterance, whereas a larger group size produces a more slowly varying intervention trajectory.

For each temporal group \(t\) and target encoder layer \(l\), the generated prefix \(P_{t,l}\) is introduced only within the self-attention computation of that layer \citep{li2021prefixtuning,liu2022ptuningv2,yang25p_interspeech}. Given the incoming speech representation \(H_{t,l}\), we prepend the prefix, apply the frozen encoder layer, and remove the prefix positions after the layer computation:
\begin{equation}
\begin{aligned}
\widetilde{H}_{t,l}
&= [P_{t,l}; H_{t,l}],\\
\widetilde{H}_{t,l+1}
&= E_l(\widetilde{H}_{t,l}),\\
H_{t,l+1}
&= \widetilde{H}_{t,l+1}[K:].
\end{aligned}
\label{eq:prefix_intervention}
\end{equation}

The prefix participates directly in self-attention and can influence how the original speech tokens interact, whereas the prefix tokens are removed before the representation is passed to the next layer. This \emph{prepend-and-strip} operation preserves the original speech token sequence length and avoids cumulative growth when prefixes are inserted across multiple layers. The effect of each prefix is carried forward through modified speech-token representations.

\subsection{Response-Supervised Listening Adaptation}

Training uses only the ground-truth response \(y\) of the downstream task with the standard autoregressive response loss,
\begin{equation}
\mathcal{L}_{\mathrm{resp}}
=
-\sum_{i=1}^{M}
\log p_{\theta,\phi}
\left(y_i \mid y_{<i},x\right).
\label{eq:response_loss}
\end{equation}

The pretrained backbone parameters \(\theta\) remain fixed, while only the steering parameters \(\phi\) are updated:
\begin{equation}
\phi
\leftarrow
\phi-\eta\nabla_{\phi}\mathcal{L}_{\mathrm{resp}}.
\label{eq:parameter_update}
\end{equation}

%% file: sections/04_experiments.tex
\section{Experiments}
\subsection{Experimental Setup}

\begin{table*}[t]
\centering
\small
\setlength{\tabcolsep}{4pt}
\renewcommand{\arraystretch}{1.08}

\begin{tabular*}{\textwidth}{
@{\extracolsep{\fill}}
llccc@{\hspace{8pt}}llccc
}
\toprule
\multicolumn{5}{c}{\textbf{Qwen2.5-Omni}} &
\multicolumn{5}{c}{\textbf{Freeze-Omni}} \\
\cmidrule(lr){1-5} \cmidrule(lr){6-10}

Method & Scale & SocialMaze & HITOM & SLUE &
Method & Scale & SocialMaze & HITOM & SLUE \\
\midrule

Raw & --
& .723/.445
& .662/.560
& .537/.415
&
Frozen & --
& .001/.000
& .105/.080
& .076/.010 \\

\midrule

LLM LoRA & $r=8$
& .965/.930
& .940/.920
& .648/.550
&
LLM LoRA & $r=5$
& .950/.900
& .892/.875
& .622/.535 \\

\midrule

LoRA & $r=8$
& .910/.820
& .889/.830
& .607/.510
&
LoRA & $r=8$
& .907/.813
& .718/.608
& .477/.390 \\

LoRA & $r=16$
& .931/.850
& .862/.817
& .626/.530
&
LoRA & $r=16$
& .930/.870
& .760/.677
& .503/.410 \\

\midrule

\multirow{4}{*}{\textbf{\textit{SHEMA}}}
& 2s
& .933/.867
& .903/.880
& .627/\textbf{.537}
&
\multirow{4}{*}{\textbf{\textit{SHEMA}}}
& $4\times$
& .915/.830
& .728/.635
& .447/.375 \\

& 4s
& \textbf{.937}/\textbf{.873}
& .920/.903
& .620/.528
&
& $8\times$
& \textbf{.925}/\textbf{.850}
& .784/.708
& \textbf{.509}/\textbf{.418} \\

& 6s
& .923/.847
& \textbf{.927}/\textbf{.908}
& .628/.528
&
& $12\times$
& .918/.835
& \textbf{.786}/\textbf{.710}
& .444/.360 \\

& 8s
& .934/.868
& .915/.892
& \textbf{.631}/\textbf{.537}
&
& $16\times$
& .902/.803
& .776/.702
& .479/.385 \\

\bottomrule
\end{tabular*}

\caption{
Test performance (F1/EM) on SocialMaze, HITOM,
and SLUE-SQA5.
All results are averaged over
three random seeds (0, 1, and 2).
Raw denotes the pretrained backbone without
task-specific adaptation.
Bold indicates the best performance among
encoder adaptation methods under the matched
parameter budget (LoRA $r=8$ and SHEMA).
}
\label{tab:main_results}
\end{table*}

\paragraph{Backbones.}
To evaluate \textbf{\textit{SHEMA}}, we use two SpeechLLMs with distinct streaming architectures: Qwen2.5-Omni \citep{xu2025qwen25omni} and Freeze-Omni \citep{wang2025freezeomni}. Qwen2.5-Omni employs block-wise audio encoding with 2-second windows, whereas Freeze-Omni uses a stateful streaming encoder with 160-ms input chunks connected to a frozen text LLM through an adapter.
These differences allow us to evaluate SHEMA across distinct temporal resolutions and streaming architectures.
As SHEMA steers representations across successive speech windows, it is primarily designed for native streaming encoders.
Applying it to non-streaming encoders requires explicit speech segmentation, potentially reducing efficiency.

\paragraph{Datasets.}
We select tasks that require both understanding spoken information and reasoning over it, allowing us to evaluate the importance of listening adaptation for downstream responses.
We evaluate on HITOM \citep{wu2023hitom}, SLUE-SQA5 \citep{shon2023sluephase2}, and SocialMaze \citep{xu2025socialmaze}, covering reasoning and spoken question answering.
HITOM and SocialMaze are converted to speech using Kokoro TTS \citep{hexgrad2025kokoro}, while SLUE-SQA5 uses real speech from Spoken Wikipedia.
We standardize all datasets to 2,000/100/200 train/dev/test examples. Further details on dataset construction and sampling
are provided in Appendix~\ref{app:dataset_construction}.
Each example is provided as a single continuous audio sequence, with temporal grouping performed only inside the model.

\paragraph{Baselines.}
We compare \textbf{\textit{SHEMA}} with LoRA \citep{hu2022lora} applied to the speech encoder. Our primary LoRA baseline utilizes \(r=8\) and \(\alpha=16\) with a comparable parameter budget, and we additionally evaluate \(r=16\) to test the effect of increased capacity. 
%Deep Prompt Tuning serves as a direct ablation of temporal conditioning. It is identical to \textbf{\textit{SHEMA}} except that it learns a fixed prefix for each layer, that is, \(G(l)\) instead of \(G(t,l)\). Its parameter budget is matched to the main LoRA \(r=8\) setting, allowing us to isolate whether performance gains come from temporally varying prefixes rather than from simply introducing trainable prompts.

\subsection{Experimental Details.}
All methods use AdamW \citep{loshchilov2019adamw} with a learning rate of \(1\times10^{-4}\), weight decay 0.01, gradient clipping at 1.0, and gradient accumulation over 8 examples. 
For \textbf{\textit{SHEMA}}, we set \(K=4\) and use embedding dimension \(d_e=64\) for \(e_t^{\mathrm{time}}\) and \(e_l^{\mathrm{layer}}\). We implement \(G_\phi\) as a two-layer MLP with hidden dimension \(d_h=467\) for Qwen2.5-Omni and \(d_h=376\) for Freeze-Omni, matching the parameter budget of LoRA \(r=8\). Prefixes are injected into all encoder layers. We sweep temporal group sizes of
\(g\in\{1,2,3,4\}\) for Qwen2.5-Omni and
\(g\in\{4,8,12,16\}\) for Freeze-Omni,
where \(g\) denotes the number of native windows
per group. All methods are trained for two epochs, and
the best checkpoint for each method is selected
based on development-set F1. Further details are provided in Table~\ref{tab:parameter_count} in Appendix~B.

\begin{table}[t]
\centering
\small
\setlength{\tabcolsep}{3.6pt}
\renewcommand{\arraystretch}{1.08}

\begin{tabular}{llcccc}
\toprule
Model & Dataset & SHEMA & (a) & (b) & (c) \\
\midrule

\multirow{3}{*}{Qwen}
& SocialMaze & \textbf{.937} & .907 & .920 & .928 \\
& HITOM      & \textbf{.927} & .860 & .899 & .882 \\
& SLUE       & \textbf{.631} & .609 & .596 & .605 \\

\midrule

\multirow{3}{*}{Freeze}
& SocialMaze & \textbf{.925} & .848 & .909 & .830 \\
& HITOM      & \textbf{.786} & .687 & .704 & .708 \\
& SLUE       & \textbf{.509} & .433 & .489 & .504 \\

\bottomrule
\end{tabular}

\caption{
Ablation of prefix conditioning strategies.
(a) Time-only conditioning;
(b) layer-only conditioning;
(c) content-aware conditioning.
Values report mean token-level F1 over three
random seeds.
SHEMA and (a) use the temporal grouping with the
highest mean F1 for each setting.
Bold indicates the best performance per setting.
}
\label{tab:ablation}
\end{table}

\subsection{Evaluation Metrics}

Since all three tasks involve free-form answer
generation with clearly defined reference answers,
we adopt SQuAD-style token-level F1 and exact
match (EM) as evaluation metrics
\citep{rajpurkar2016squad}.
Predictions and references are normalized by
lowercasing, removing punctuation and articles
(\texttt{a}, \texttt{an}, \texttt{the}), and
standardizing whitespace.
F1 measures token-level overlap as the harmonic
mean of precision and recall, while EM requires
an exact match between normalized predictions
and references.

\subsection{Main Results}

Table~\ref{tab:main_results} reports the F1 and EM scores
across two SpeechLLM backbones and three downstream tasks.
Under a comparable parameter budget,
\textbf{\textit{SHEMA}} outperforms encoder LoRA ($r=8$)
in all six backbone--task settings on both metrics,
with particularly notable gains on HITOM.
Moreover, \textbf{\textit{SHEMA}} achieves higher F1
than the higher-capacity encoder LoRA ($r=16$)
in five of six settings, despite using fewer
trainable parameters.

The optimal temporal grouping varies across
backbones and tasks, indicating that the appropriate
temporal resolution depends on the listening context.
Although LLM LoRA achieves higher performance,
\textbf{\textit{SHEMA}} remains competitive in several
settings while keeping the LLM entirely frozen.
These results demonstrate that temporal--depth
conditioning provides an effective and
parameter-efficient means of adapting how
frozen SpeechLLMs process incoming speech.

\subsection{Ablation Study}

We evaluate temporal--depth conditioning by comparing
\textbf{\textit{SHEMA}} with three alternative strategies,
as shown in Table~\ref{tab:ablation}.
\textbf{\textit{SHEMA}} consistently outperforms
time-only and layer-only conditioning across all
six settings. Time-only conditioning causes
substantial degradation on Freeze-Omni, while
layer-only conditioning underperforms across
both backbones, highlighting the benefit of
joint temporal--depth conditioning.

To assess the necessity of content-dependent
adaptation, we also evaluate a content-aware
variant that generates prefixes from the final
hidden representations of the preceding temporal
group. While achieving comparable performance
in several settings, it generally underperforms
\textbf{\textit{SHEMA}}, particularly on Freeze-Omni.
Furthermore, content-aware conditioning introduces
additional computation and sequential dependencies
during training and inference.
These findings motivate our choice of temporal--depth conditioning as an effective and efficient approach to adapting the listening process of frozen SpeechLLMs. Further implementation details
are provided in the Appendix ~\ref{app:content_aware}.

%% file: sections/05_analysis.tex
\section{Analysis}

\begin{figure}[h]
    \centering
    \includegraphics[width=\columnwidth]{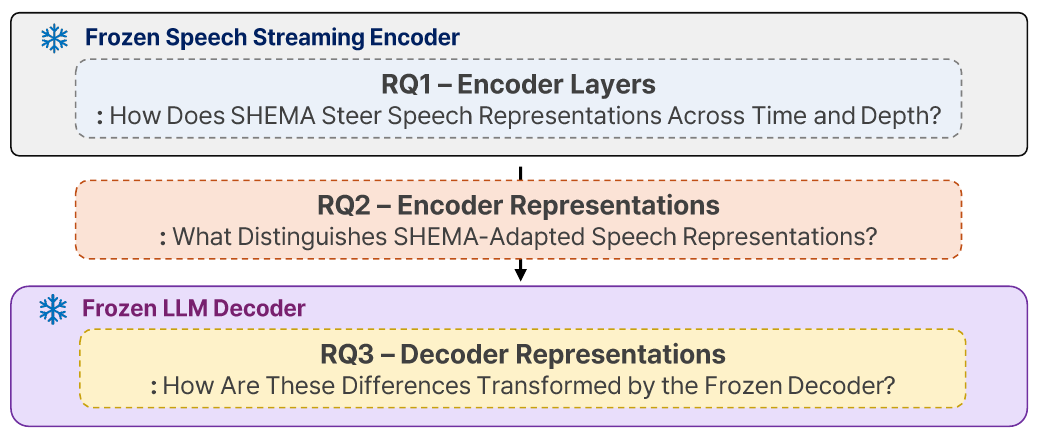}
    \caption{
    Overview of the three research questions.
    }
    \label{fig:analysis_overview}
\end{figure}

\begin{figure}[t]
    \centering
    \includegraphics[width=\columnwidth]{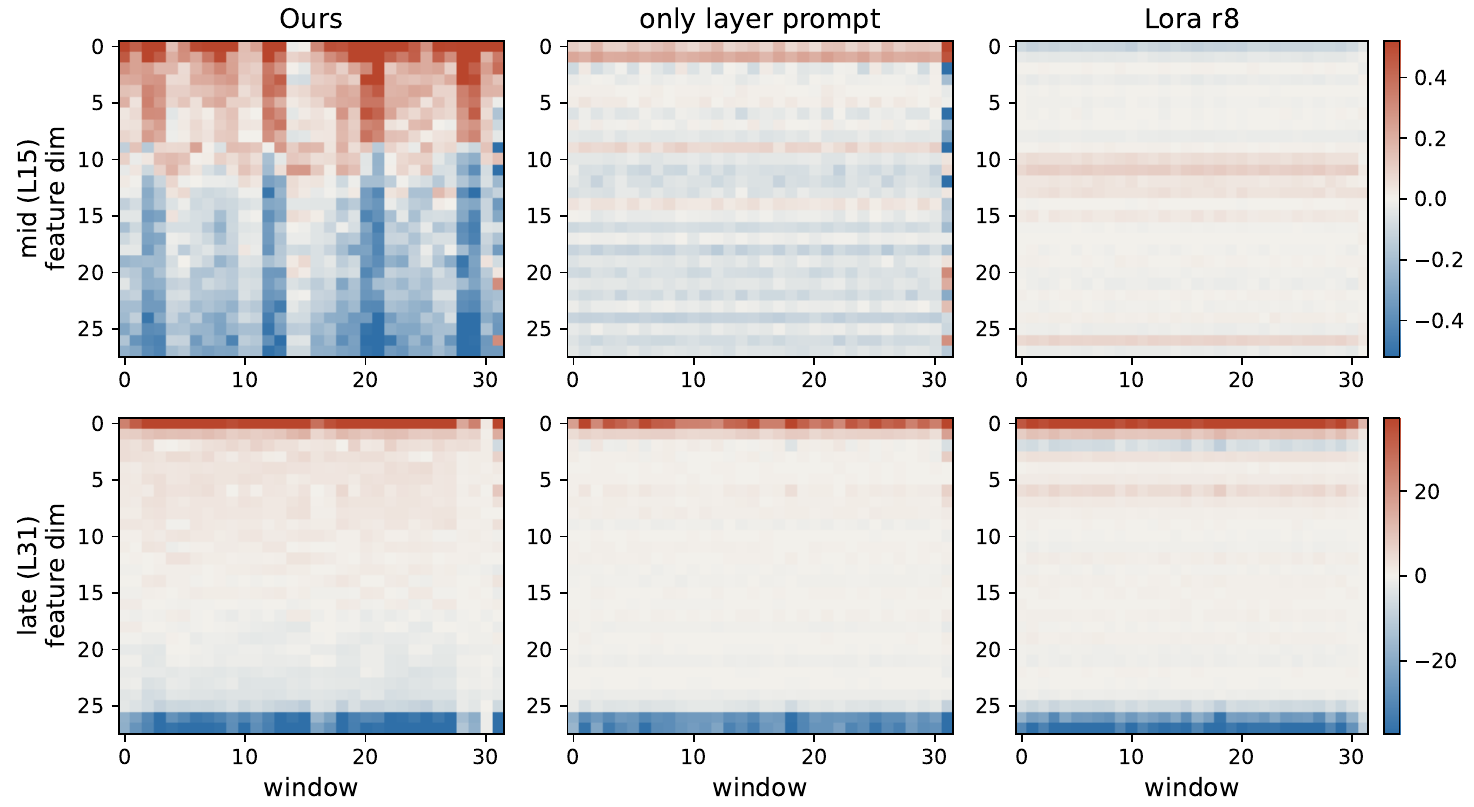}
    \vspace{4pt}
    \includegraphics[width=\columnwidth]{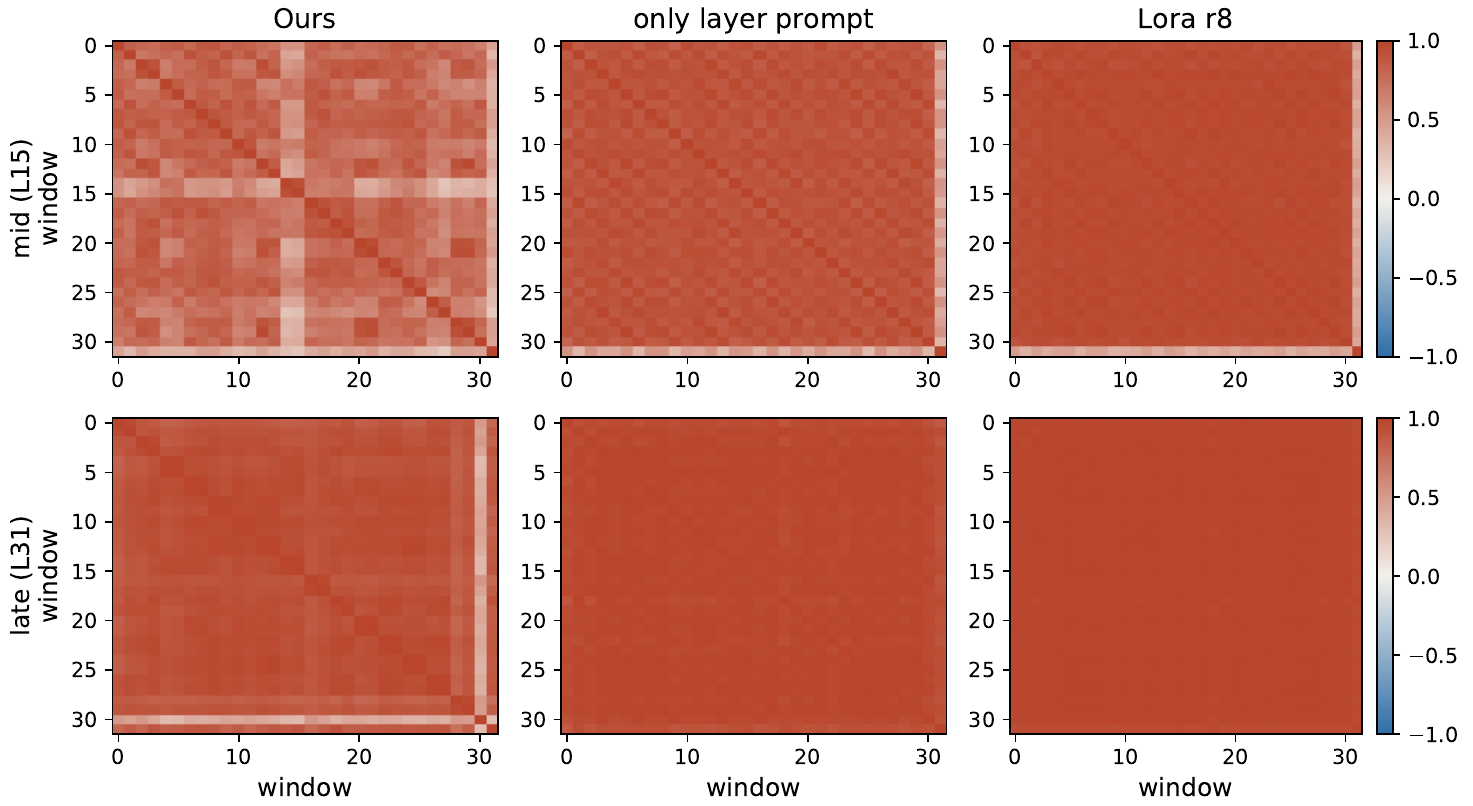}
    \caption{
    Temporal representation perturbations on a representative Qwen2.5-Omni SocialMaze example.
    \textbf{Top:} Feature-wise perturbations across temporal windows.
    \textbf{Bottom:} Pairwise cosine similarity of perturbation directions.
    Middle and late encoder layers are shown.
    }
    \label{fig:temporal_steering_qwen}
\end{figure}

We analyze SHEMA across three stages, as illustrated
in Figure~\ref{fig:analysis_overview}.
We first examine temporal--depth steering within
the speech encoder layers (RQ1), then investigate the
geometry and functional importance of the overall speech encoder representations (RQ2).
Finally, we trace how these changes are
transformed through the frozen LLM decoder (RQ3).

\subsection{RQ1: How Does SHEMA Steer Speech Representations Across Time and Depth?}

\paragraph{Temporal Representation Dynamics.}
We first examine how SHEMA alters speech representations
across temporal windows.
For the same speech input, we define the
frozen-relative perturbation as
\begin{equation}
\delta_{w,l}
=
H^{\mathrm{method}}_{w,l}
-
H^{\mathrm{frozen}}_{w,l},
\label{eq:rq1}
\end{equation}
where $w$ and $l$ denote the temporal window
and encoder layer, respectively.
This perturbation isolates the representation
changes induced by each adaptation method
under identical speech input.

Figure~\ref{fig:temporal_steering_qwen} visualizes these perturbations across temporal windows and encoder layers.
While DPT and LoRA exhibit relatively stable perturbation patterns, SHEMA shows pronounced changes across successive windows, suggesting more temporally differentiated representation steering.
Additional visualiations for Freeze-Omni are provided
in Appendix Figure~\ref{fig:temporal_steering_freeze},
and quantitative analyses of temporal variance
and directional similarity are reported in
Appendix~\ref{app:temporal_steering}

\paragraph{Functional Importance of Temporal--Depth Assignments.}
While the preceding analysis shows that SHEMA induces distinct representation changes across temporal windows and encoder layers, it remains unclear whether these variations are functionally important for prediction. To examine this, we assess whether disrupting the learned temporal--depth assignments degrades performance through four inference-time interventions: \textit{Time-shuffled} randomly permutes temporal prefixes per sample, \textit{Time-reversed} reverses their order, \textit{Fixed-first} repeats the first prefix across windows, and \textit{Layer-shuffled} permutes prefixes across encoder layers.

Table~\ref{tab:prefix_intervention} shows that all four
interventions reduce F1 across all six settings.
Notably, layer shuffling causes the largest degradation
in every setting, highlighting the importance of
assigning prefixes to their learned encoder depths.
Among temporal interventions, reversing the prefix
order generally produces larger drops than random
shuffling, suggesting that the learned temporal
progression matters beyond simply using distinct
prefixes across windows.
These findings demonstrate that SHEMA's effectiveness
depends on the learned temporal--depth assignments,
rather than merely introducing additional prefix tokens.

\begin{table}[t]
\centering
\caption{
Effect of temporal--depth prefix interventions.
Original reports token-level F1 (\%), while (a)--(d) report changes in percentage points relative to Original.
(a) Time-shuffled, (b) Time-reversed, (c) Fixed-first, and (d) Layer-shuffled.
Q and F denote Qwen2.5-Omni and Freeze-Omni, respectively. F1 averaged (mean) over n=200 test samples per setting.
}
\label{tab:prefix_intervention}
\small
\setlength{\tabcolsep}{4pt}
\renewcommand{\arraystretch}{1.05}
\begin{tabular}{lccccc}
\toprule
\textbf{Setting} & \textbf{Original} &
\textbf{(a)} & \textbf{(b)} &
\textbf{(c)} & \textbf{(d)} \\
\midrule
Q / SocialMaze
& \textbf{94.25} & -7.25 & -10.50 & -13.25 & -20.00 \\
Q / HITOM
& \textbf{92.25} & -9.75 & -16.35 & -15.20 & -14.90 \\
Q/ SLUE
& \textbf{64.06} & -1.04 & -3.47 & -4.31 & -8.33 \\
\midrule
F / SocialMaze
& \textbf{94.25} & -1.50 & -2.00 & -0.25 & -24.25 \\
F/ HITOM
& \textbf{82.05} & -7.47 & -11.65 & -15.00 & -30.97 \\
F / SLUE
& \textbf{53.18} & -1.80 & -7.79 & -2.59 & -33.09 \\
\bottomrule
\end{tabular}
\vspace{2pt}
\end{table}

\subsection{RQ2: What Changes in the Speech
Representations Produced by SHEMA?}

While RQ1 examined representation changes across
individual temporal windows and encoder layers,
we now investigate the overall perturbation
geometry at the encoder output ($H_E$)
and the LLM input ($H_P$).

Following Eq.~\eqref{eq:rq1}, we construct
token-level perturbation matrices $\Delta H_E$
and $\Delta H_P$ by comparing adapted and frozen
representations under identical speech inputs
at the encoder and projector outputs, respectively.
We measure their effective rank using the
singular-value participation ratio:
\begin{equation}
r_{\mathrm{eff}}(\Delta H)
=
\frac{\left(\sum_i \sigma_i\right)^2}
{\sum_i \sigma_i^2},
\label{eq:rq2}
\end{equation}
where $\sigma_i$ denotes the singular values of
the perturbation matrix $\Delta H$.
A higher effective rank indicates that
the perturbation is distributed across more
effective directions rather than concentrated
in a few dominant directions.

\begin{table}[t]
\centering
\caption{
Effective rank of representation perturbations at the
encoder output ($H_E$) and projector output ($H_P$).
Values are medians over 200 test samples.
Bold indicates the highest rank per setting and stage.
}
\label{tab:effective_rank}
\small
\setlength{\tabcolsep}{3pt}
\renewcommand{\arraystretch}{1.05}
\begin{tabular}{llccc}
\toprule
\textbf{Stage} & \textbf{Method}
& \textbf{SocialMaze} & \textbf{HITOM} & \textbf{SLUE} \\
\midrule
\multicolumn{5}{l}{\textbf{Qwen2.5-Omni}} \\
\midrule
\multirow{3}{*}{$H_E$}
& SHEMA
& \textbf{56.16} & \textbf{143.03} & \textbf{116.68} \\
& LoRA$_8$
& 53.83 & 91.66 & 60.54 \\
& LoRA$_{16}$
& 49.63 & 83.31 & 53.28 \\
\addlinespace[2pt]
\multirow{3}{*}{$H_P$}
& SHEMA
& 147.53 & \textbf{207.97} & \textbf{152.84} \\
& LoRA$_8$
& 109.77 & 133.38 & 99.18 \\
& LoRA$_{16}$
& \textbf{163.42} & 179.88 & 137.78 \\
\midrule
\multicolumn{5}{l}{\textbf{Freeze-Omni}} \\
\midrule
\multirow{3}{*}{$H_E$}
& SHEMA
& \textbf{160.64} & \textbf{171.86} & \textbf{195.28} \\
& LoRA$_8$
& 112.75 & 82.34 & 103.22 \\
& LoRA$_{16}$
& 124.97 & 80.93 & 103.24 \\
\addlinespace[2pt]
\multirow{3}{*}{$H_P$}
& SHEMA
& \textbf{89.16} & \textbf{101.85} & \textbf{97.11} \\
& LoRA$_8$
& 65.14 & 87.11 & 65.07 \\
& LoRA$_{16}$
& 64.05 & 86.06 & 56.46 \\
\bottomrule
\end{tabular}
\end{table}

\paragraph{Representation Geometry.}

Table~\ref{tab:effective_rank} shows that SHEMA achieves the highest effective rank at the encoder output ($H_E$) in all six settings and at the LLM input ($H_P$) in five.
This indicates that SHEMA distributes its perturbations across a broader set of effective directions than LoRA.
Rather than concentrating representation changes along a few dominant directions, SHEMA induces more multidimensional perturbations in the speech representations delivered to the frozen LLM.

\begin{figure}[t]
    \centering
    \includegraphics[width=\columnwidth]{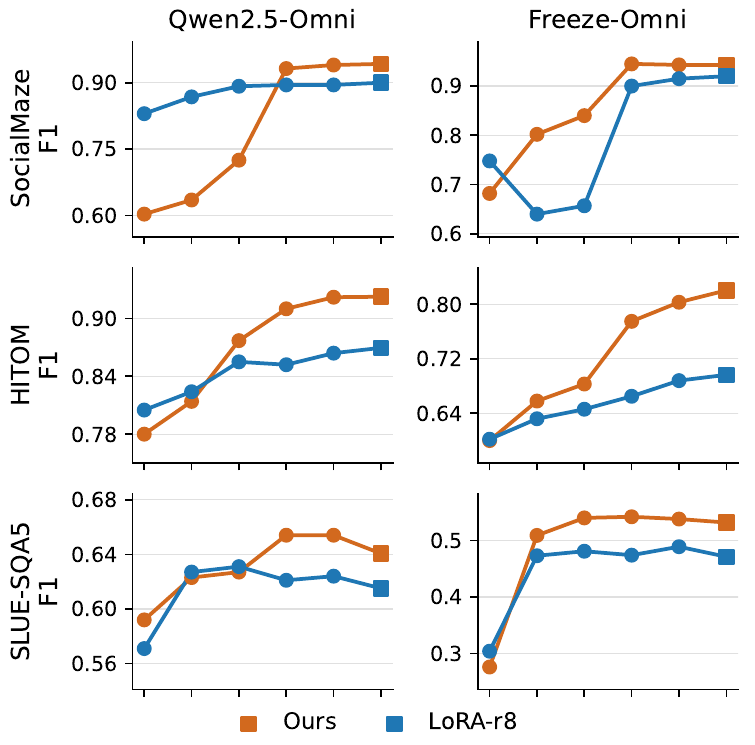}
    \caption{
    Rank-truncation recovery across six backbone--dataset settings.
    The x-axis denotes the retained perturbation rank
    $r \in \{1, 4, 16, 64, 256, \mathrm{full}\}$.
    }
    \label{fig:rank_recovery}
\end{figure}

\paragraph{Functional Importance of
Multidimensional Perturbations.}
We further examine whether the broader
perturbation geometry observed in SHEMA
is functionally relevant to prediction.
We truncate the perturbation at the LLM input
($\Delta H_P$) to its top
$r \in \{1,4,16,64,256,\mathrm{full}\}$
singular directions while preserving
its original Frobenius norm.

Figure~\ref{fig:rank_recovery} shows that
SHEMA is generally more sensitive to severe
rank truncation than LoRA, particularly on
reasoning tasks.
Restoring additional directions substantially
recovers SHEMA's performance in these settings,
whereas LoRA exhibits smaller changes.
The effect is less consistent on SLUE-SQA5,
where intermediate ranks can occasionally
match or exceed the full-rank performance.
Together, these findings suggest that
SHEMA's predictions often depend on
information distributed across multiple
perturbation directions, although higher
effective rank alone does not guarantee
better task performance.
Detailed quantitative results are provided in Table~\ref{tab:rank_truncation} in Appendix~E.

\begin{figure}[t]
    \centering
    \includegraphics[width=\columnwidth]{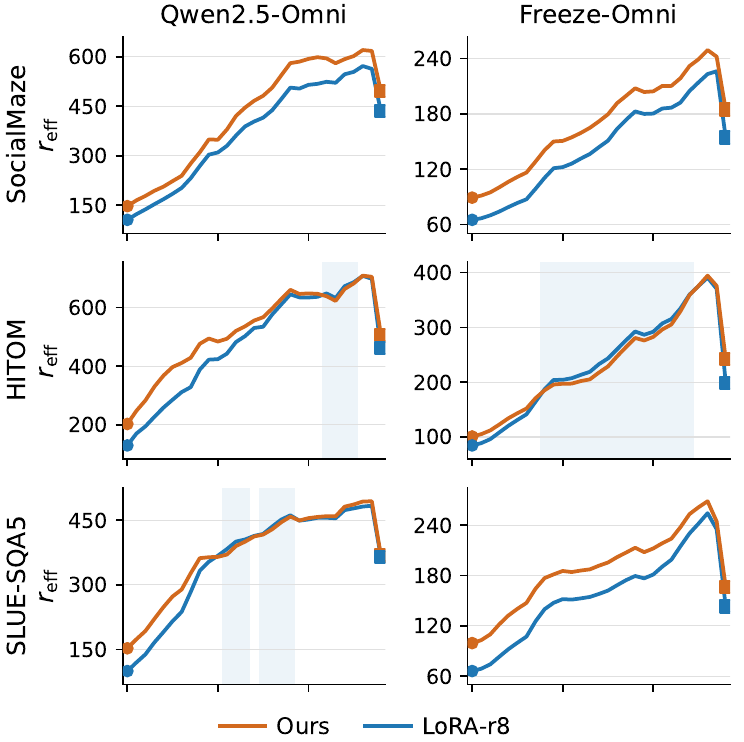}
    \caption{
Effective rank of representation perturbations across frozen LLM decoder layers.
Shaded regions indicate layers where LoRA exceeds SHEMA. Squares mark the final decoder layer.
    The x-axis spans decoder layers from input to output.
    }
    \label{fig:decoder_rank_trajectory}
\end{figure}

\subsection{RQ3: How Does the Frozen Decoder Process These Changes?}

We investigate how the representation perturbations
identified in RQ2 evolve through the frozen LLM decoder.
Following Eq.~\eqref{eq:rq1}, we define the perturbation
at decoder layer $k$ as
$\Delta H_k = H_k^{\mathrm{method}} - H_k^{\mathrm{frozen}}$,
where $k=0$ denotes the decoder input and $k=L$
the final layer.
We measure the effective rank of $\Delta H_k$
using Eq.~\eqref{eq:rq2} and quantify its
relative magnitude growth as
\begin{equation}
R_{\mathrm{norm}}(k)
=
\frac{\|\Delta H_k\|_F}
{\|\Delta H_0\|_F}.
\label{eq:decoder_norm}
\end{equation}
This ratio measures how much the perturbation
is amplified relative to its magnitude at the
decoder input, rather than changes in the
full hidden representation.

\paragraph{Perturbation Geometry Across Decoder Layers.}
Table~\ref{tab:decoder_geometry} shows that SHEMA
exhibits higher perturbation effective rank than LoRA
at both the decoder input and output across all six settings.
In contrast, LoRA consistently exhibits greater
relative perturbation-norm growth.
This indicates that SHEMA maintains a more multidimensional
output perturbation despite lower relative
amplification through the frozen decoder.

Figure~\ref{fig:decoder_rank_trajectory} further shows
that effective rank generally increases through decoder
layers for both methods.
Although LoRA temporarily surpasses SHEMA at
intermediate layers in some settings, SHEMA
recovers a higher effective rank at the output
in all six settings.
These results show that the broader perturbation
geometry induced by SHEMA is not merely confined
to the speech encoder, but remains distinguishable
at the output of the frozen decoder.

\begin{table}[t]
\centering
\caption{
Perturbation geometry at the frozen decoder input (\(r_0\))
and output (\(r_L\)), with relative norm growth
(\(R_{\mathrm{norm}}\)).
Values are means over 200 test samples (SHEMA / LoRA r8).
Bold indicates the higher value.
}
\label{tab:decoder_geometry}
\small
\setlength{\tabcolsep}{3pt}
\renewcommand{\arraystretch}{1.05}
\begin{tabular}{lccc}
\toprule
\textbf{Setting} &
\textbf{\(r_0\)} &
\textbf{\(r_L\)} &
\textbf{\(R_{\mathrm{norm}}\)} \\
\midrule
Q / HITOM
& \textbf{203.0}/129.9
& \textbf{507.3}/461.2
& 6.75/\textbf{10.23} \\
Q / SocialMaze
& \textbf{147.5}/106.1
& \textbf{495.4}/435.1
& 5.45/\textbf{6.00} \\
Q / SLUE
& \textbf{152.7}/99.8
& \textbf{368.2}/365.1
& 5.94/\textbf{6.96} \\
\midrule
F / HITOM
& \textbf{100.9}/84.6
& \textbf{242.1}/199.3
& 4.75/\textbf{6.08} \\
F / SocialMaze
& \textbf{89.2}/65.2
& \textbf{184.8}/154.5
& 4.05/\textbf{4.21} \\
F / SLUE
& \textbf{99.4}/66.1
& \textbf{166.3}/143.2
& 5.24/\textbf{5.45} \\
\bottomrule
\end{tabular}
\end{table}

%% file: sections/06_conclusion.tex
\section{Conclusion}
We introduced SHEMA, which adapts frozen SpeechLLMs through temporal--depth-conditioned prefixes trained solely with response supervision. SHEMA outperforms parameter-matched encoder LoRA and conventional prompt tuning across six settings. Our analyses demonstrate temporally differentiated, multidimensional representation steering that remains observable through the frozen LLM decoder.

%% file: sections/07_limitations.tex
\section{Limitations}

Our evaluation covers two SpeechLLM backbones and
three tasks, two of which use TTS-synthesized speech,
limiting generalization to real-world conditions.
We partially address this limitation by including
SLUE-SQA5, which contains natural speech.
Furthermore, SHEMA conditions prefixes on temporal
position and encoder depth rather than speech content,
and thus does not fully realize context-adaptive
listening. Nevertheless, our ablation results show
that content-aware conditioning provides limited
performance benefits while introducing additional
computational costs and sequential dependencies.
Future work will explore incorporating preceding
speech context directly into the encoder during
pretraining, enabling more genuinely context-adaptive
listening.

%% file: sections/08_Appendix.tex
\clearpage
\section*{Appendix}

\appendix

\begin{table*}[t]
\centering
\small
\setlength{\tabcolsep}{6pt}
\renewcommand{\arraystretch}{1.15}

\begin{tabular*}{\textwidth}{
@{\extracolsep{\fill}}lccccc
}
\toprule
\textbf{Setting}
& \textbf{Normal F1}
& \textbf{Zeroed F1}
& \textbf{Shuffled F1}
& \textbf{$\Delta$Zeroed [95\% CI]}
& \textbf{$\Delta$Shuffled [95\% CI]} \\
\midrule

Qwen / SocialMaze
& .9275 & .7225 & .8925
& \textbf{+.2050 [.1625, .2450]}
& \textbf{+.0350 [.0100, .0600]} \\

Qwen / HITOM
& .8790 & .6945 & .8758
& \textbf{+.1845 [.1225, .2450]}
& +.0032 [-.0103, .0180] \\

Qwen / SLUE-SQA5
& .6409 & .5366 & .6409
& \textbf{+.1043 [.0417, .1713]}
& +.0000 [-.0150, .0150] \\

\midrule

Freeze / SocialMaze
& .8300 & .7125 & .7975
& \textbf{+.1175 [.0775, .1550]}
& \textbf{+.0325 [.0100, .0575]} \\

Freeze / HITOM
& .7300 & .6030 & .7065
& \textbf{+.1270 [.0630, .1920]}
& +.0235 [-.0040, .0530] \\

Freeze / SLUE-SQA5
& .5038 & .4005 & .4959
& \textbf{+.1033 [.0462, .1654]}
& +.0080 [-.0079, .0254] \\

\bottomrule
\end{tabular*}

\caption{
Causal intervention results for content-aware prefix
conditioning across six backbone--dataset settings
($n=200$ test examples per setting).
Normal uses the preceding window's original hidden
state, Zeroed replaces it with the learned
initialization vector, and Shuffled randomly permutes
preceding hidden states across temporal windows.
$\Delta$ denotes the F1 decrease relative to Normal,
with paired-bootstrap 95\% confidence intervals
in brackets.
Bold indicates statistically significant degradation
(95\% CI excluding zero).
}
\label{tab:content_causal}
\end{table*}

\section{Dataset Construction and Splits}
\label{app:dataset_construction}

\paragraph{HITOM.}
We generate 9,000 stories using the original
rule-based generator \citep{wu2023hitom}.
We construct new train/dev/test partitions
using a fixed random seed (0), rather than
reusing the original data splits.

\paragraph{SocialMaze.}
We sample examples from the easy configuration
of SocialMaze \citep{xu2025socialmaze} and
construct train/dev/test partitions with seed 0.

\paragraph{SLUE-SQA5.}
We subsample the official training, validation,
and test partitions \citep{shon2023sluephase2}
using seed 0, preserving the original split
boundaries.

\paragraph{Cross-Backbone Consistency.}
Each dataset contains 2,000/100/200 train/dev/test
examples. Identical data partitions are used
for Qwen2.5-Omni and Freeze-Omni.

\section{Parameter Budget}

We match the trainable parameter counts of SHEMA
and encoder LoRA ($r=8$) as closely as possible.
Encoder LoRA ($r=16$) uses twice the parameters
of its $r=8$ counterpart, while LLM LoRA is
configured with a comparable parameter budget.
Detailed parameter counts are provided in
Table~\ref{tab:parameter_count}.
Notably, SHEMA achieves comparable or superior
performance to encoder LoRA ($r=16$) with
approximately half the trainable parameters,
demonstrating its effectiveness in
parameter-efficient speech encoder adaptation.

\section{Content-Aware Prefix Conditioning}
\label{app:content_aware}

We implement a content-aware variant that generates
prefixes from the final hidden representation of
the preceding speech window:
\begin{equation}
P_t = G_\phi(\mathrm{sg}(c_{t-1})),
\end{equation}
where $\mathrm{sg}$ denotes stop-gradient and
$G_\phi$ is a two-layer MLP with GELU activation.
A learnable vector initializes $c_{-1}$ for the
first window. Unlike SHEMA, this variant uses
neither temporal nor layer embeddings, and
broadcasts the same prefix across all encoder layers.

Speech windows are processed sequentially, with
stop-gradient applied between windows to avoid
backpropagation through the recurrent chain.
The resulting speech representations are concatenated
and passed to the frozen LLM.
Only the prefix generator is trained using response
cross-entropy loss, while the encoder and LLM
remain frozen. Training follows the same two-epoch
configuration as SHEMA.

\paragraph{Causal Intervention Analysis.}
To examine whether the content-aware variant
relies on preceding speech representations,
we evaluate three inference-time conditions:
\textit{Normal} uses the preceding window's
hidden state, \textit{Zeroed} replaces it with
the learned initialization vector, and
\textit{Shuffled} randomly permutes hidden states
across windows.
Zeroed tests content necessity, while Shuffled
tests temporal specificity.

Table~\ref{tab:content_causal} shows that removing
content conditioning significantly reduces F1
across all six settings, with paired-bootstrap
95\% confidence intervals excluding zero.
However, shuffling content produces significant
degradation only on SocialMaze for both backbones.
This suggests that content conditioning contributes
to prediction broadly, whereas sensitivity to
its temporal assignment varies across tasks.
The stronger sensitivity on SocialMaze may reflect
its reliance on tracking temporally ordered
social interactions.

\begin{table}[t]
\centering
\small
\setlength{\tabcolsep}{5pt}
\renewcommand{\arraystretch}{1.1}

\begin{tabular*}{\columnwidth}{
@{\extracolsep{\fill}}llcc
}
\toprule
\textbf{Model} & \textbf{Method}
& \textbf{Dim. / Rank} & \textbf{Params.} \\
\midrule
\multirow{4}{*}{Qwen}
& SHEMA      & $d_h=467$ & 2,429,843 \\
& LoRA       & $r=8$     & 2,621,440 \\
& LoRA       & $r=16$    & 5,242,880 \\
& LLM LoRA   & $r=8$     & 2,523,136 \\
\midrule
\multirow{4}{*}{Freeze}
& SHEMA      & $d_h=376$ & 1,571,960 \\
& LoRA       & $r=8$     & 1,572,864 \\
& LoRA       & $r=16$    & 3,145,728 \\
& LLM LoRA   & $r=5$     & 1,576,960 \\
\bottomrule
\end{tabular*}

\caption{
Trainable parameter counts and configurations
across two SpeechLLM backbones.
$d_h$ denotes the hidden dimension of
the SHEMA prefix generator, and $r$
denotes the LoRA rank.
}
\label{tab:parameter_count}
\end{table}

\begin{figure}[t]
    \centering
    \includegraphics[width=\columnwidth]{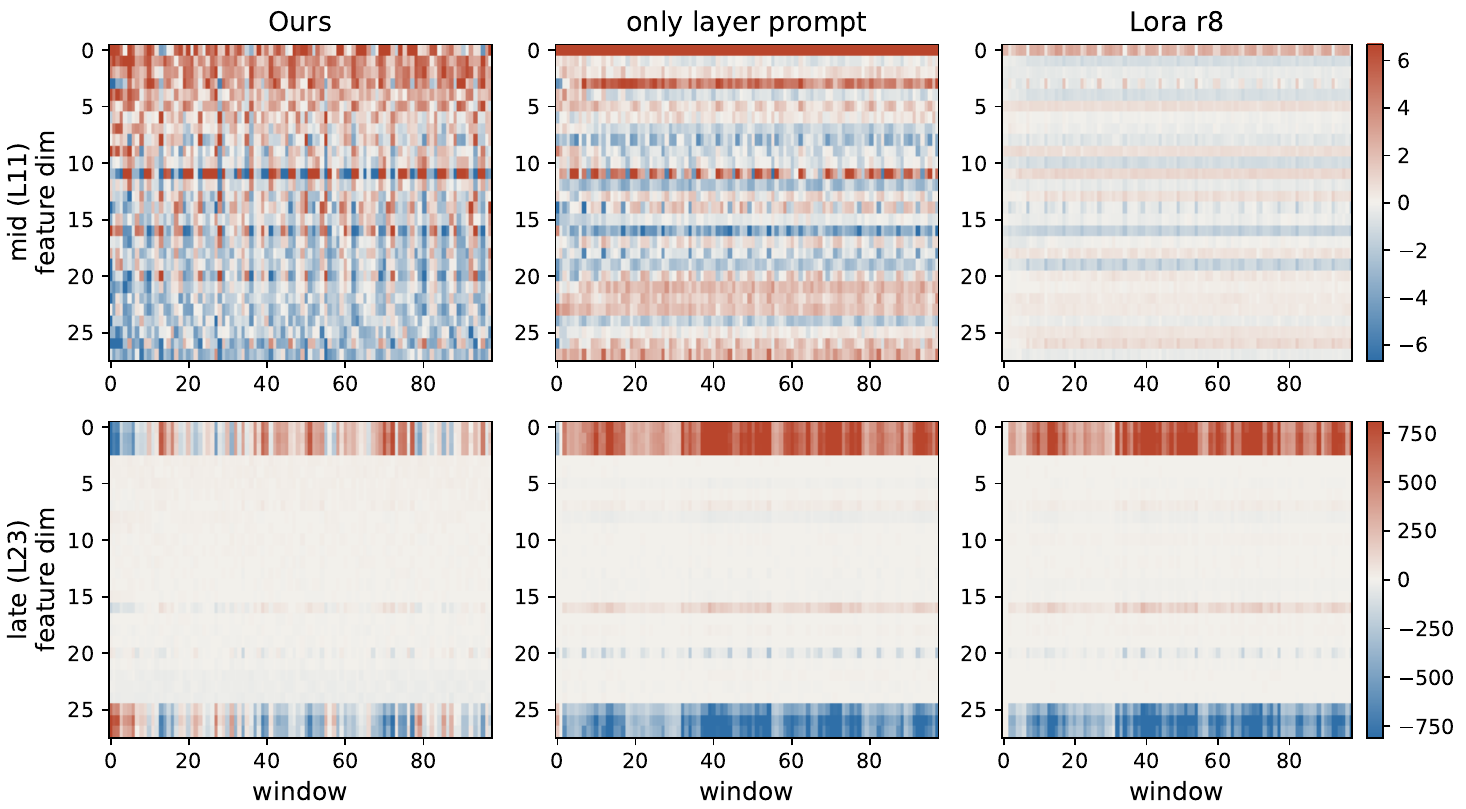}
    \vspace{4pt}
    \includegraphics[width=\columnwidth]{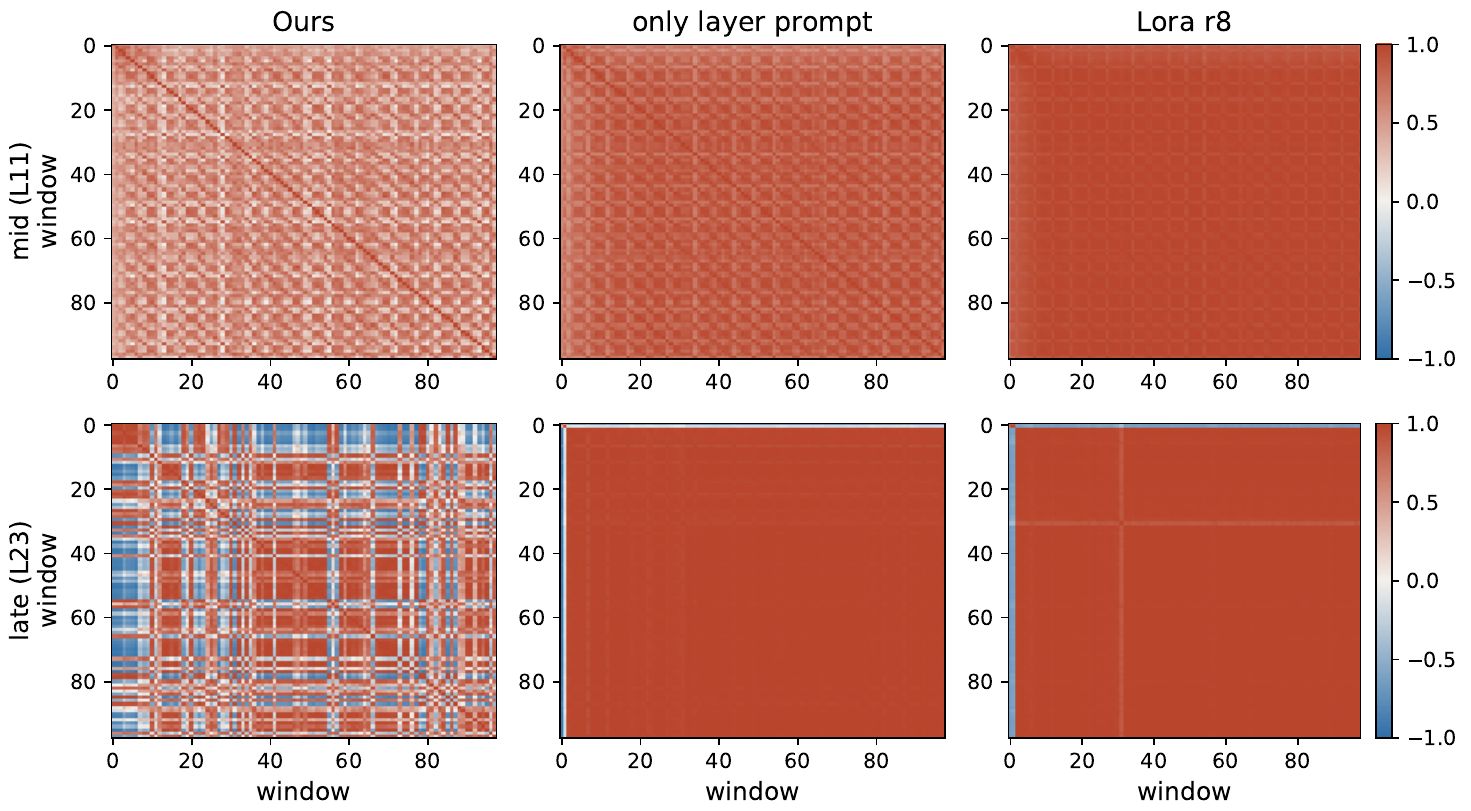}
    \caption{
    Temporal representation perturbations on a representative freeze-omni SocialMaze example.
    \textbf{Top:} Feature-wise perturbations across temporal windows.
    \textbf{Bottom:} Pairwise cosine similarity of perturbation directions.
    Middle and late encoder layers are shown.
    }
    \label{fig:temporal_steering_freeze}
\end{figure}

\section{Additional Temporal Steering Analyses}
\label{app:temporal_steering}

This section provides additional visualizations
and quantitative measurements supporting RQ1.

\subsection{Freeze-Omni Visualization}

Figure~\ref{fig:temporal_steering_freeze}
extends the temporal perturbation analysis to
Freeze-Omni.
While layer-only prompting and LoRA exhibit
relatively stable perturbation patterns across
windows, SHEMA produces more temporally varying
representations, particularly in the late encoder
layers.
The pairwise cosine similarity matrices further
show that SHEMA induces more diverse perturbation
directions across windows, whereas the baselines
maintain largely similar directions.
These observations support the temporal steering
behavior identified in Qwen2.5-Omni, suggesting
that SHEMA's temporal differentiation extends
across distinct speech encoder architectures.

\subsection{Temporal Perturbation Variance}

We measure the variance of representation
perturbations across temporal windows to quantify
how strongly each method changes its representations
over time.
Table~\ref{tab:temporal_variance} reports the
median ratio of each baseline's temporal variance
to SHEMA's within the same backbone--task setting.

DPT and LoRA exhibit only 0.15--0.42 and
0.00--0.02 times SHEMA's temporal variance,
respectively, across all six settings.
These results indicate that SHEMA produces
substantially greater temporal variation in
representation perturbations, whereas DPT
and LoRA induce relatively stable changes
across successive speech windows.

\section{Detailed Rank-Truncation Results}
\label{app:rank_truncation}

Table~\ref{tab:rank_truncation} provides
the complete results of the norm-preserving
rank-truncation experiments in RQ2.
For each method, we retain the top
$r\in\{1,4,16,64,256\}$ singular directions
and rescale the truncated perturbation
to preserve its original Frobenius norm.
Each entry reports F1 and its difference
from the full-perturbation condition.

SHEMA exhibits a larger rank-one performance
drop than LoRA in five of six settings,
with particularly substantial degradation
on SocialMaze and HITOM.
As more directions are restored, SHEMA generally
recovers its performance, suggesting that
its predictions rely on information distributed
across multiple perturbation directions.
However, intermediate ranks occasionally
outperform the full perturbation, particularly
on SLUE-SQA5, indicating that preserving
all directions is not always necessary
for optimal prediction.

\begin{table*}[t]
\centering
\small
\setlength{\tabcolsep}{4pt}
\renewcommand{\arraystretch}{1.13}

\begin{tabular*}{\textwidth}{
@{\extracolsep{\fill}}llcccccc
}
\toprule
\textbf{Setting} & \textbf{Method}
& $r=1$ & $r=4$ & $r=16$
& $r=64$ & $r=256$ & \textbf{Full} \\
\midrule

\multirow{2}{*}{Qwen / SocialMaze}
& SHEMA
& .603 (-.340) & .635 (-.307)
& .725 (-.218) & .932 (-.010)
& .940 (-.003) & .943 \\
& LoRA r8
& .830 (-.070) & .868 (-.032)
& .892 (-.008) & .895 (-.005)
& .895 (-.005) & .900 \\
\midrule

\multirow{2}{*}{Qwen / HITOM}
& SHEMA
& .780 (-.142) & .814 (-.108)
& .877 (-.045) & .910 (-.012)
& .922 (0.000) & .923 \\
& LoRA r8
& .805 (-.064) & .824 (-.045)
& .855 (-.015) & .852 (-.018)
& .864 (-.005) & .870 \\
\midrule

\multirow{2}{*}{Qwen / SLUE}
& SHEMA
& .592 (-.049) & .623 (-.018)
& .627 (-.013) & .654 (+.013)
& .654 (+.013) & .641 \\
& LoRA r8
& .571 (-.044) & .627 (+.012)
& .631 (+.016) & .621 (+.006)
& .624 (+.009) & .615 \\
\midrule

\multirow{2}{*}{Freeze / SocialMaze}
& SHEMA
& .682 (-.260) & .802 (-.140)
& .840 (-.103) & .945 (+.002)
& .943 (0.000) & .943 \\
& LoRA r8
& .748 (-.172) & .640 (-.280)
& .657 (-.263) & .900 (-.020)
& .915 (-.005) & .920 \\
\midrule

\multirow{2}{*}{Freeze / HITOM}
& SHEMA
& .600 (-.221) & .658 (-.163)
& .683 (-.137) & .775 (-.045)
& .803 (-.018) & .821 \\
& LoRA r8
& .602 (-.095) & .632 (-.064)
& .646 (-.051) & .665 (-.031)
& .688 (-.008) & .697 \\
\midrule

\multirow{2}{*}{Freeze / SLUE}
& SHEMA
& .276 (-.256) & .509 (-.023)
& .540 (+.008) & .542 (+.010)
& .538 (+.006) & .532 \\
& LoRA r8
& .304 (-.168) & .473 (+.002)
& .481 (+.010) & .474 (+.003)
& .489 (+.018) & .471 \\

\bottomrule
\end{tabular*}

\caption{
Detailed results of norm-preserving rank truncation
across six backbone--dataset settings.
Each cell reports token-level F1, with the change
relative to the full-rank perturbation in parentheses.
Negative values indicate performance degradation
after truncation.
Values are rounded to three decimal places.
}
\label{tab:rank_truncation}
\end{table*}

\begin{table}[h]
\centering
\small
\setlength{\tabcolsep}{6pt}
\begin{tabular}{lcc}
\toprule
Setting & DPT / Ours & LoRA / Ours \\
\midrule
Qwen / SocialMaze   & 0.16$\times$ & 0.00$\times$ \\
Qwen / HITOM        & 0.42$\times$ & 0.02$\times$ \\
Qwen / SLUE-SQA5    & 0.15$\times$ & 0.01$\times$ \\
Freeze / SocialMaze & 0.33$\times$ & 0.02$\times$ \\
Freeze / HITOM      & 0.24$\times$ & 0.01$\times$ \\
Freeze / SLUE-SQA5  & 0.28$\times$ & 0.00$\times$ \\
\bottomrule
\end{tabular}
\caption{Temporal variance of representation perturbations relative to SHEMA (Ours). Each entry is the median ratio of a baseline's across-window perturbation variance to SHEMA's, computed over $N{=}20$ held-out test samples per setting ($N{=}15$ for Freeze/HITOM).}
\label{tab:temporal_variance}
\end{table}

\begin{table}[h]
\centering
\small
\setlength{\tabcolsep}{3pt}
\begin{tabular}{lccc}
\toprule
Setting & Ours & DPT & LoRA \\
\midrule
Qwen / SocialMaze
& 0.87$\pm$0.05 & 0.91$\pm$0.04 & 0.96$\pm$0.02 \\
Qwen / HITOM
& 0.81$\pm$0.05 & 0.92$\pm$0.03 & 0.71$\pm$0.12 \\
Qwen / SLUE-SQA5
& 0.78$\pm$0.09 & 0.90$\pm$0.05 & 0.95$\pm$0.02 \\
Freeze / SocialMaze
& 0.54$\pm$0.05 & 0.89$\pm$0.05 & 0.97$\pm$0.00 \\
Freeze / HITOM
& 0.78$\pm$0.06 & 0.89$\pm$0.03 & 0.95$\pm$0.02 \\
Freeze / SLUE-SQA5
& 0.78$\pm$0.08 & 0.86$\pm$0.09 & 0.92$\pm$0.09 \\
\bottomrule
\end{tabular}
\caption{Adjacent-window cosine similarity of perturbation directions. Lower values indicate stronger directional changes across time.}
\label{tab:direction_similarity}
\end{table}

\subsection{Adjacent-Window Directional Similarity}

While temporal variance measures the extent of
representation changes, we further examine whether
their directions also vary across windows.
We compute cosine similarity between perturbations
in adjacent speech windows, where lower similarity
indicates greater directional changes.

Table~\ref{tab:direction_similarity} shows that
SHEMA exhibits lower similarity than DPT in all
six settings and lower similarity than LoRA
in five settings.
Notably, LoRA generally maintains highly similar
perturbation directions across windows, whereas
SHEMA induces more temporally differentiated
directions.
The exception is Qwen/HITOM, where LoRA shows
lower similarity than SHEMA.
Together with the variance analysis, these
findings suggest that SHEMA's temporal steering
involves changes in both perturbation magnitude
and direction rather than merely scaling
a fixed perturbation pattern.

%% file: reference.bib
@article{chu2024qwen2audio,
  title = {{Qwen2-Audio Technical Report}},
  author = {Chu, Yunfei and Xu, Jin and Yang, Qian and Wei, Haojie and Wei, Xipin and Guo, Zhifang and Leng, Yichong and Lv, Yuanjun and He, Jinzheng and Lin, Junyang and Zhou, Chang and Zhou, Jingren},
  journal = {arXiv preprint arXiv:2407.10759},
  year = {2024},
  url = {https://arxiv.org/abs/2407.10759}
}

@inproceedings{tang2024salmonn,
  title = {{SALMONN}: Towards Generic Hearing Abilities for Large Language Models},
  author = {Tang, Changli and Yu, Wenyi and Sun, Guangzhi and Chen, Xianzhao and Tan, Tian and Li, Wei and Lu, Lu and Ma, Zejun and Zhang, Chao},
  booktitle = {The Twelfth International Conference on Learning Representations},
  year = {2024},
  url = {https://openreview.net/forum?id=14rn7HpKVk}
}

@article{xu2025qwen25omni,
  title = {{Qwen2.5-Omni Technical Report}},
  author = {Xu, Jin and Guo, Zhifang and He, Jinzheng and Hu, Hangrui and He, Ting and Bai, Shuai and Chen, Keqin and Wang, Jialin and Fan, Yang and Dang, Kai and Zhang, Bin and Wang, Xiong and Chu, Yunfei and Lin, Junyang},
  journal = {arXiv preprint arXiv:2503.20215},
  year = {2025},
  url = {https://arxiv.org/abs/2503.20215}
}

@inproceedings{wang2025freezeomni,
  title = {{Freeze-Omni}: A Smart and Low Latency Speech-to-speech Dialogue Model with Frozen {LLM}},
  author = {Wang, Xiong and Li, Yangze and Fu, Chaoyou and Zhang, Yike and Shen, Yunhang and Xie, Lei and Li, Ke and Sun, Xing and Ma, Long},
  booktitle = {Proceedings of the 42nd International Conference on Machine Learning},
  series = {Proceedings of Machine Learning Research},
  volume = {267},
  pages = {63345--63354},
  year = {2025},
  publisher = {PMLR},
  url = {https://proceedings.mlr.press/v267/wang25aw.html}
}

@inproceedings{ma2024lslm,
  title = {Language Model Can Listen While Speaking},
  author = {Ma, Ziyang and Song, Yakun and Du, Chenpeng and Cong, Jian and Chen, Zhuo and Wang, Yuping and Wang, Yuxuan and Chen, Xie},
  booktitle = {Proceedings of the AAAI Conference on Artificial Intelligence},
  volume = {39},
  number = {23},
  pages = {24831--24839},
  year = {2025},
  doi = {10.1609/aaai.v39i23.34665},
  url = {https://ojs.aaai.org/index.php/AAAI/article/view/34665}
}

@article{defossez2024moshi,
  title = {{Moshi}: A Speech-Text Foundation Model for Real-Time Dialogue},
  author = {D{\'e}fossez, Alexandre and Mazar{\'e}, Laurent and Orsini, Manu and Royer, Am{\'e}lie and P{\'e}rez, Patrick and J{\'e}gou, Herv{\'e} and Grave, Edouard and Zeghidour, Neil},
  journal = {arXiv preprint arXiv:2410.00037},
  year = {2024},
  url = {https://arxiv.org/abs/2410.00037}
}

@inproceedings{shih2025thinkwhilelistening,
  title = {Can Speech {LLMs} Think while Listening?},
  author = {Shih, Yi-Jen and Raj, Desh and Wu, Chunyang and Zhou, Wei and Bong, SK and Gaur, Yashesh and Mahadeokar, Jay and Kalinli, Ozlem and Seltzer, Mike},
  booktitle = {International Conference on Learning Representations},
  year = {2026},
  url = {https://proceedings.iclr.cc/paper_files/paper/2026/hash/75c45fca2aa416ada062b26cc4fb7641-Abstract-Conference.html}
}

@inproceedings{hu2022lora,
  title = {{LoRA}: Low-Rank Adaptation of Large Language Models},
  author = {Hu, Edward J. and Shen, Yelong and Wallis, Phillip and Allen-Zhu, Zeyuan and Li, Yuanzhi and Wang, Shean and Wang, Lu and Chen, Weizhu},
  booktitle = {International Conference on Learning Representations},
  year = {2022},
  url = {https://openreview.net/forum?id=nZeVKeeFYf9}
}

@inproceedings{li2021prefixtuning,
  title = {Prefix-Tuning: Optimizing Continuous Prompts for Generation},
  author = {Li, Xiang Lisa and Liang, Percy},
  booktitle = {Proceedings of the 59th Annual Meeting of the Association for Computational Linguistics and the 11th International Joint Conference on Natural Language Processing (Volume 1: Long Papers)},
  pages = {4582--4597},
  year = {2021},
  publisher = {Association for Computational Linguistics},
  doi = {10.18653/v1/2021.acl-long.353},
  url = {https://aclanthology.org/2021.acl-long.353/}
}

@inproceedings{liu2022ptuningv2,
  title = {{P}-Tuning: Prompt Tuning Can Be Comparable to Fine-tuning Across Scales and Tasks},
  author = {Liu, Xiao and Ji, Kaixuan and Fu, Yicheng and Tam, Weng and Du, Zhengxiao and Yang, Zhilin and Tang, Jie},
  booktitle = {Proceedings of the 60th Annual Meeting of the Association for Computational Linguistics (Volume 2: Short Papers)},
  pages = {61--68},
  year = {2022},
  publisher = {Association for Computational Linguistics},
  doi = {10.18653/v1/2022.acl-short.8},
  url = {https://aclanthology.org/2022.acl-short.8/}
}

@inproceedings{zhang2023speechgpt,
  title = {{SpeechGPT}: Empowering Large Language Models with Intrinsic Cross-Modal Conversational Abilities},
  author = {Zhang, Dong and Li, Shimin and Zhang, Xin and Zhan, Jun and Wang, Pengyu and Zhou, Yaqian and Qiu, Xipeng},
  booktitle = {Findings of the Association for Computational Linguistics: EMNLP 2023},
  pages = {15757--15773},
  year = {2023},
  publisher = {Association for Computational Linguistics},
  doi = {10.18653/v1/2023.findings-emnlp.1055},
  url = {https://aclanthology.org/2023.findings-emnlp.1055/}
}

@inproceedings{wu2026flair,
  title = {The Silent Thought: Modeling Internal Cognition in Full-Duplex Spoken Dialogue Models via Latent Reasoning},
  author = {Wu, Donghang and Zhang, Tianyu and Li, Yuxin and Liu, Hexin and Chen, Chen and Chng, Eng Siong and Bengio, Yoshua},
  booktitle = {Proceedings of the 43rd International Conference on Machine Learning},
  year = {2026},
  note = {Accepted to ICML 2026; final proceedings URL not verified},
  url = {https://arxiv.org/abs/2603.17837}
}

@inproceedings{jia2022vpt,
  title = {Visual Prompt Tuning},
  author = {Jia, Menglin and Tang, Luming and Chen, Bor-Chun and Cardie, Claire and Belongie, Serge and Hariharan, Bharath and Lim, Ser-Nam},
  booktitle = {Computer Vision -- ECCV 2022},
  year = {2022},
  url = {https://www.ecva.net/papers/eccv_2022/papers_ECCV/html/4175_ECCV_2022_paper.php}
}

@inproceedings{yoon2023intapt,
  title = {{INT}apt: Information-Theoretic Adversarial Prompt Tuning for Enhanced Non-Native Speech Recognition},
  author = {Yoon, Eunseop and Yoon, Hee Suk and Harvill, John and Hasegawa-Johnson, Mark and Yoo, Chang},
  booktitle = {Findings of the Association for Computational Linguistics: ACL 2023},
  pages = {9893--9902},
  year = {2023},
  doi = {10.18653/v1/2023.findings-acl.627},
  url = {https://aclanthology.org/2023.findings-acl.627/}
}

@inproceedings{yang25p_interspeech,
  title = {{Adapting Whisper for Parameter-efficient Code-Switching Speech Recognition via Soft Prompt Tuning}},
  author = {Yang, Hongli and Peng, Yizhou and Huang, Hao and Li, Sheng},
  booktitle = {Interspeech 2025},
  pages = {5203--5207},
  year = {2025},
  doi = {10.21437/Interspeech.2025-2549},
  url = {https://www.isca-archive.org/interspeech_2025/yang25p_interspeech.html}
}

@inproceedings{li24e_interspeech,
  title = {{Parameter-efficient Fine-tuning of Speaker-Aware Dynamic Prompts for Speaker Verification}},
  author = {Li, Zhe and Mak, Man-wai and Lee, Hung-yi and Meng, Helen},
  booktitle = {Interspeech 2024},
  pages = {2675--2679},
  year = {2024},
  doi = {10.21437/Interspeech.2024-295},
  url = {https://www.isca-archive.org/interspeech_2024/li24e_interspeech.html}
}

@inproceedings{shanks2026,
  title = {{Shanks}: Simultaneous Hearing and Thinking for Spoken Language Models},
  author = {Chiang, Cheng-Han and Wang, Xiaofei and Li, Linjie and Lin, Chung-Ching and Lin, Kevin and Liu, Shujie and Wang, Zhendong and Yang, Zhengyuan and Lee, Hung-yi and Wang, Lijuan},
  booktitle = {Proceedings of the 64th Annual Meeting of the Association for Computational Linguistics (Volume 1: Long Papers)},
  pages = {8951--8972},
  year = {2026},
  doi = {10.18653/v1/2026.acl-long.404},
  url = {https://aclanthology.org/2026.acl-long.404/}
}

@inproceedings{wu2023hitom,
  title = {Hi-{T}o{M}: A Benchmark for Evaluating Higher-Order Theory of Mind Reasoning in Large Language Models},
  author = {Wu, Yufan and He, Yinghui and Jia, Yilin and Mihalcea, Rada and Chen, Yulong and Deng, Naihao},
  booktitle = {Findings of the Association for Computational Linguistics: EMNLP 2023},
  pages = {10691--10706},
  year = {2023},
  publisher = {Association for Computational Linguistics},
  doi = {10.18653/v1/2023.findings-emnlp.717},
  url = {https://aclanthology.org/2023.findings-emnlp.717/}
}

@inproceedings{shon2023sluephase2,
  title = {{SLUE} Phase-2: A Benchmark Suite of Diverse Spoken Language Understanding Tasks},
  author = {Shon, Suwon and Arora, Siddhant and Lin, Chyi-Jiunn and Pasad, Ankita and Wu, Felix and Sharma, Roshan and Wu, Wei-Lun and Lee, Hung-yi and Livescu, Karen and Watanabe, Shinji},
  booktitle = {Proceedings of the 61st Annual Meeting of the Association for Computational Linguistics (Volume 1: Long Papers)},
  year = {2023},
  publisher = {Association for Computational Linguistics},
  url = {https://aclanthology.org/2023.acl-long.496/}
}

@inproceedings{xu2025socialmaze,
  title = {{SocialMaze}: A Benchmark for Evaluating and Enhancing Social Reasoning in Large Language Models in Complex Social Environments},
  author = {Xu, Zixiang and Wang, Yanbo and Huang, Yue and Zhuang, Haomin and Zhou, Yujun and Ye, Jiayi and Li, Sixian and Song, Zirui and Gao, Lang and Wang, Chenxi and Chen, Zhaorun and Pan, Wang and Zhao, Yue and Zhao, Jieyu and Zhang, Xiangliang and Chen, Xiuying},
  booktitle = {Findings of the Association for Computational Linguistics: EMNLP 2026},
  year = {2026},
  publisher = {Association for Computational Linguistics},
  note = {Accepted; proceedings metadata forthcoming},
  eprint = {2505.23713},
  archivePrefix = {arXiv},
  url = {https://arxiv.org/abs/2505.23713}
}

@misc{hexgrad2025kokoro,
  title = {{Kokoro-82M}},
  author = {{hexgrad}},
  year = {2025},
  howpublished = {Hugging Face model repository},
  url = {https://huggingface.co/hexgrad/Kokoro-82M}
}

@inproceedings{loshchilov2019adamw,
  title = {Decoupled Weight Decay Regularization},
  author = {Loshchilov, Ilya and Hutter, Frank},
  booktitle = {International Conference on Learning Representations},
  year = {2019},
  url = {https://openreview.net/forum?id=Bkg6RiCqY7}
}

@inproceedings{rajpurkar2016squad,
  title = {{SQuAD}: 100,000+ Questions for Machine Comprehension of Text},
  author = {Rajpurkar, Pranav and Zhang, Jian and Lopyrev, Konstantin and Liang, Percy},
  booktitle = {Proceedings of the 2016 Conference on Empirical Methods in Natural Language Processing},
  pages = {2383--2392},
  year = {2016},
  publisher = {Association for Computational Linguistics},
  doi = {10.18653/v1/D16-1264},
  url = {https://aclanthology.org/D16-1264/}
}

@misc{das2024speechverse,
  title = {SpeechVerse: A Large-scale Generalizable Audio Language Model},
  author = {Das, Nilaksh and Dingliwal, Saket and Ronanki, Srikanth and Paturi, Rohit and Huang, Zhaocheng and Mathur, Prashant and Yuan, Jie and Bekal, Dhanush and Niu, Xing and Jayanthi, Sai Muralidhar and others},
  year = {2024},
  eprint = {2405.08295},
  archivePrefix = {arXiv},
  url = {https://arxiv.org/abs/2405.08295}
}

@inproceedings{shan2025enhancing,
  title = {Enhancing Speech Large Language Models with Prompt-Aware Mixture of Audio Encoders},
  author = {Shan, Weiqiao and Li, Yuang and Zhang, Yuhao and Luo, Yingfeng and Xu, Chen and Zhao, Xiaofeng and Meng, Long and Lu, Yunfei and Zhang, Min and Yang, Hao and Xiao, Tong and Zhu, JingBo},
  booktitle = {Proceedings of the 2025 Conference on Empirical Methods in Natural Language Processing},
  pages = {19305--19320},
  year = {2025},
  publisher = {Association for Computational Linguistics},
  doi = {10.18653/v1/2025.emnlp-main.974},
  url = {https://aclanthology.org/2025.emnlp-main.974/}
}

@article{liang2025acoustic,
  title = {Acoustic Prompt Tuning: Empowering Large Language
           Models With Audition Capabilities},
  author = {Liang, Jinhua and Liu, Xubo and Wang, Wenwu
            and Plumbley, Mark D. and Phan, Huy
            and Benetos, Emmanouil},
  journal = {IEEE Transactions on Audio, Speech and
             Language Processing},
  volume = {33},
  pages = {949--961},
  year = {2025},
  doi = {10.1109/TASLPRO.2025.3533375}
}

@inproceedings{baskar24_interspeech,
  title = {Speech Prefix-Tuning with {RNNT} Loss for
           Improving {LLM} Predictions},
  author = {Baskar, Murali Karthick and Rosenberg, Andrew
            and Ramabhadran, Bhuvana and Gaur, Neeraj
            and Meng, Zhong},
  booktitle = {Interspeech 2024},
  pages = {1895--1899},
  year = {2024},
  doi = {10.21437/Interspeech.2024-1903}
}

@inproceedings{deng2025wav2prompt,
  title = {{Wav2Prompt}: End-to-End Speech Prompt Learning
           and Task-based Fine-tuning for Text-based {LLM}s},
  author = {Deng, Keqi and Sun, Guangzhi
            and Woodland, Phil},
  booktitle = {Proceedings of the 2025 Conference of the
               Nations of the Americas Chapter of the
               Association for Computational Linguistics:
               Human Language Technologies
               (Volume 1: Long Papers)},
  pages = {6940--6956},
  year = {2025},
  publisher = {Association for Computational Linguistics},
  doi = {10.18653/v1/2025.naacl-long.354},
  url = {https://aclanthology.org/2025.naacl-long.354/}
}
